\documentclass[letterpaper]{article} 
\usepackage{aaai2027}  
\usepackage[hyphens]{url}  
\usepackage{graphicx} 
\usepackage{natbib}  
\usepackage{caption} 
\usepackage{algorithm}

\usepackage{newfloat}
\usepackage{listings}
\DeclareCaptionStyle{ruled}{labelfont=normalfont,labelsep=colon,strut=off} 
\floatstyle{ruled}
\newfloat{listing}{tb}{lst}{}
\floatname{listing}{Listing}

\usepackage{booktabs}
\usepackage{booktabs}
\usepackage{graphicx}
\usepackage{subcaption}
\usepackage{amsmath}
\usepackage{amssymb}
\usepackage{multirow}
\usepackage[table]{xcolor}
\usepackage{arydshln}
\usepackage[most]{tcolorbox}
\usepackage{algorithm}
\usepackage{algpseudocode}

\title{CacheWhisper: Efficient Latent Communication for Multi-LLM Collaboration via Cache Sketch Sharing}
\author{
    Yibin Wang\textsuperscript{\rm 1,2,3},
    Hongcheng Li\textsuperscript{\rm 1,3}\corresponding,
    Xiaoyan Gu\textsuperscript{\rm 1,2,3}\corresponding,
    Rong Yin\textsuperscript{\rm 4},
    Yanwei Liu\textsuperscript{\rm 1,3},
    Weiping Wang\textsuperscript{\rm 1}
}
\affiliations{
    \textsuperscript{\rm 1}Institute of Information Engineering, Chinese Academy of Sciences, Beijing, China\\
    \textsuperscript{\rm 2}School of Cyber Security, University of Chinese Academy of Sciences, Beijing, China\\
    \textsuperscript{\rm 3}State Key Laboratory of Cyberspace Security Defense, Beijing, China\\
    \textsuperscript{\rm 4}School of Cyber Science and Technology, Beihang University, Beijing, China\\
    wangyibin18@mails.ucas.ac.cn, \{lihongcheng, guxiaoyan, liuyanwei, wangweiping\}@iie.ac.cn, yinrong@buaa.edu.cn
}

\begin{document}

\maketitle

\begin{abstract}
Multi-LLM collaboration has emerged as a promising paradigm for solving complex tasks with complementary model capabilities. Existing collaborative systems predominantly rely on text-based communication, which suffers from decoding latency, semantic loss, and growing context overhead. Recent studies have explored cache-level latent collaboration methods, which enable richer semantic transfer by sharing KV caches as a communication interface between models. However, they require transmitting large layer-wise cache states whose size scales with context length and model architecture, incurring substantial communication cost. In this paper, we propose \textbf{CacheWhisper}, a lightweight yet efficient cache sketch sharing framework for latent collaboration among LLM agents. Instead of transmitting the full KV cache, CacheWhisper distills layer-wise key and value caches into fixed-size input-conditioned thought sketches, which serve as a compact latent communication interface. Specifically, the sharer utilizes a query-based Thought Sketcher to summarize the sharer's layer-wise caches into compact sketches, while the receiver uses a Thought Reader to retrieve relevant sketch information and fuses it into the receiver cache to enhance its subsequent decoding. Extensive experiments on reasoning and knowledge-intensive benchmarks show that CacheWhisper achieves comparable or higher accuracy than existing collaboration methods, and reduces cross-device communication by orders of magnitude compared with full KV-cache transfer.
\end{abstract}

\begin{links}
    \link{Code}{https://github.com/Sooyibin/CacheWhisper}
\end{links}

\section{Introduction}

Large language models (LLMs) have rapidly advanced \cite{deepseek-r1, gpt5} and are now widely deployed across diverse domains, including mathematical reasoning \cite{qwen2-math}, code generation \cite{qwen2-coder}, scientific question answering \cite{science} and tool use \cite{search-r1}.  Consequently, solving complex real-world tasks increasingly calls for collaboration among multiple LLM agents rather than reliance on a single monolithic model. In such multi-agent systems, agents communicate with each other to contribute complementary insights that must be integrated to produce a final response. This emerging paradigm has shifted LLM inference from isolated model-centric reasoning to system-level collaborative intelligence \cite{multi-servey, owl, reso}.

\begin{figure}[t!]
    \centering
    \setlength{\abovecaptionskip}{5pt}
    \begin{subfigure}{0.95\linewidth}
        \centering
        
        \includegraphics[width=\linewidth]{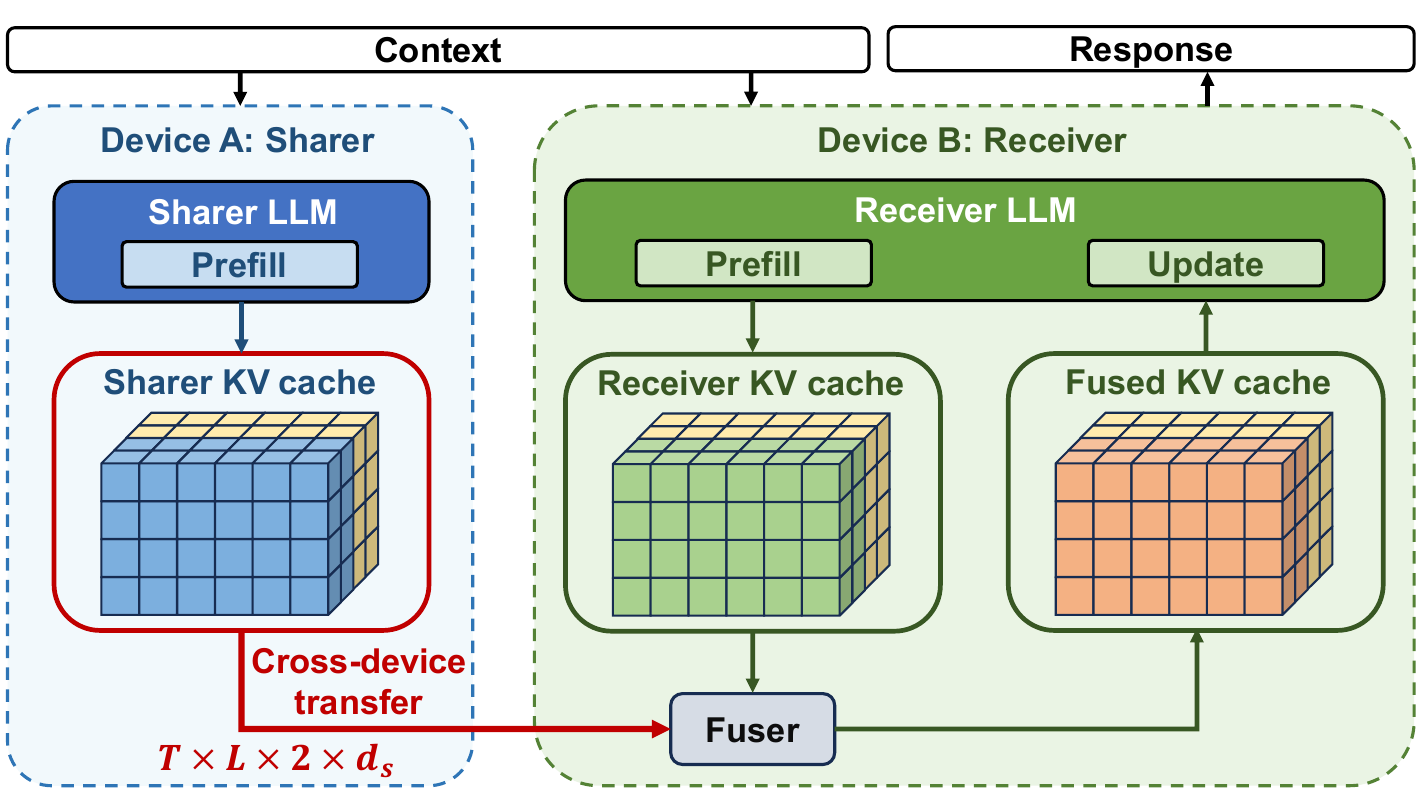}
        \caption{Cache-level collaboration (C2C) in a distributed setting.}
        \label{fig:c2c_deployment}
    \end{subfigure}

    \begin{subfigure}{0.95\linewidth}
        \centering
        \setlength{\abovecaptionskip}{0pt}
        \includegraphics[width=\linewidth]{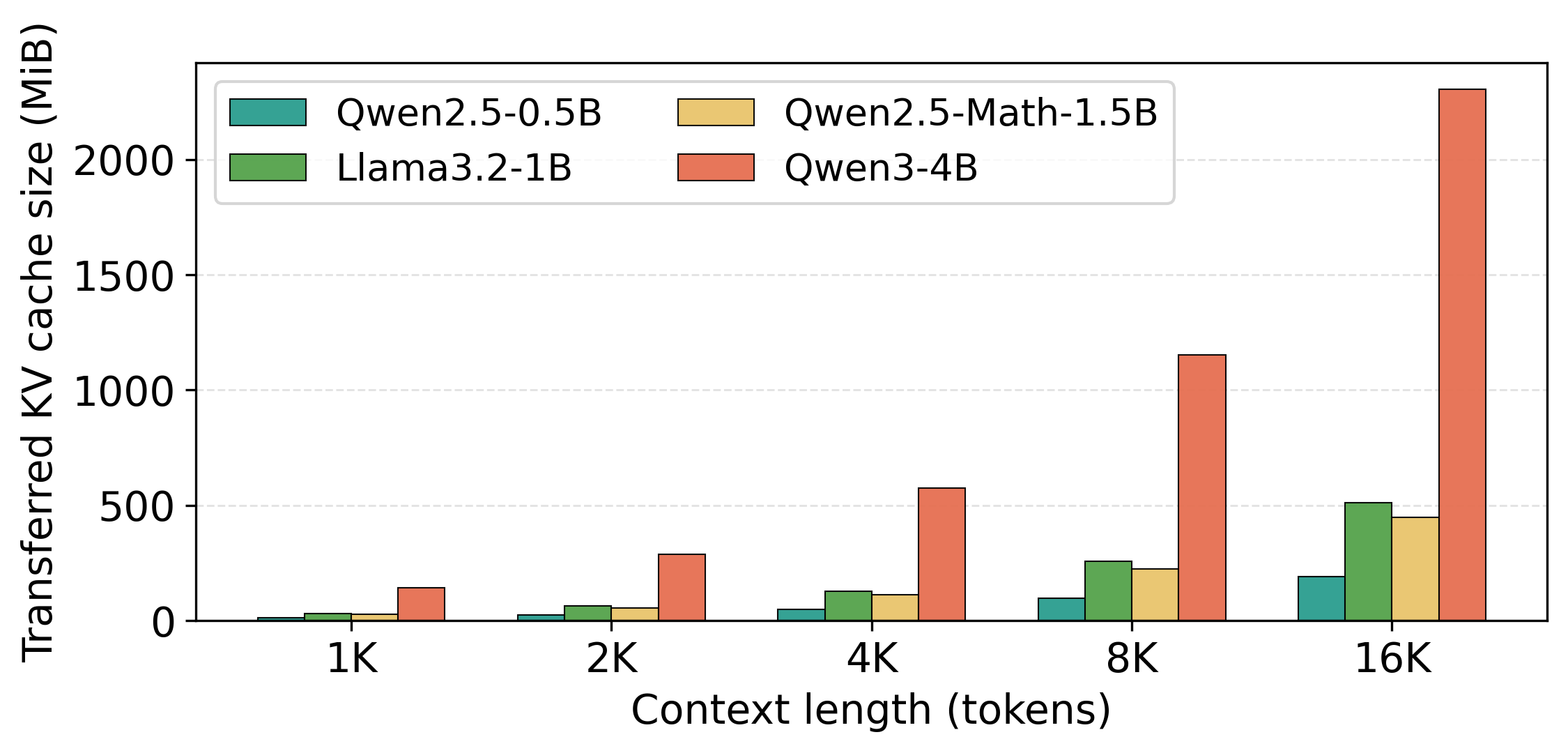}
        \caption{Estimated cross-device KV cache transmission size.}
        \label{fig:kv_cache_cost}
    \end{subfigure}

    \caption{
    Deployment overhead of cache-level communication. (a) C2C requires cross-device KV cache transfer when the models are deployed separately. (b) The KV cache transfer size grows rapidly with context length and model scale.
    }
    \label{fig:c2c_limitation}
\end{figure}

Existing multi-agent systems predominantly rely on text-based communication as the interface among agents. These systems assign agents specialized roles for different subtasks such as planning, reasoning or summarization, and exchange intermediate results through natural language messages \cite{chain-of-agents, connecting, debate, mixture}. Typically, one agent analyzes its context and produces a reasoning trace, then appends the generated text to the context of another agent, which continues reasoning based on the accumulated messages.
Despite its flexibility, text-based communication remains inefficient in multi-agent collaboration, where agents must repeatedly convert their internal states into autoregressively generated token sequences, incurring decoding latency and semantic loss while continuously expanding the context across rounds.
To overcome these limitations in multi-agent systems, recent studies explore latent collaboration, where models exchange internal continuous representations rather than explicit text \cite{c2c, thought, latentmas}. A representative method is Cache-to-Cache (C2C), which directly projects and fuses the sharer model’s KV cache into the receiver model, enabling richer semantic transfer while avoiding intermediate text generation \cite{c2c}.

However, this form of cache-level collaboration remains communication-intensive in realistic multi-agent systems. When agents are deployed on separate devices or services, cache fusion requires at least one party to transfer the key and value states of all context tokens across multiple model layers. Figure~\ref{fig:c2c_deployment} illustrates a receiver-side deployment of C2C, where the sharer sends its full layer-wise KV cache to the receiver for fusion. Consequently, the communication payload grows linearly with both context length and model size, increasing from megabytes for short contexts to gigabytes in long-context settings, as shown in Figure~\ref{fig:kv_cache_cost}. This raises a key question: \textit{how can cache-level latent collaboration preserve its benefits of rich semantic sharing within a bounded communication budget?}

To address this challenge, we propose \textbf{CacheWhisper}, a lightweight cache sketch sharing framework for efficient latent collaboration among LLM agents. Instead of transmitting the sharer's full layer-wise KV cache, CacheWhisper uses compact latent sketches as the communication interface. On the sharer side, a Thought Sketcher distills the full KV cache into a fixed number of input-conditioned latent thought sketches, consisting of a key sketch and a value sketch. Only these compact sketches are transmitted across devices, making the communication cost independent of the sharer's context length and model size. On the receiver side, a Thought Reader uses the receiver's own KV states to actively read relevant source information from the received sketches and fuse it into the receiver cache for subsequent decoding. In this way, CacheWhisper preserves the semantic advantages of cache-level collaboration with a fixed-budget latent communication interface. Extensive experiments on representative benchmarks demonstrate that CacheWhisper achieves a better accuracy-efficiency trade-off than direct cache sharing. Notably, CacheWhisper scales efficiently with both model size and context length, maintaining a fixed communication payload across sharers while achieving a receiver-side time-to-first-token of only 0.45s for contexts longer than 8K tokens, with a 19.3$\times$ speedup over C2C.

Our main contributions are summarized as follows.
\begin{itemize}
    \item We reveal the communication inefficiency of cache-level collaboration in cross-device deployment, where transmitting context-level KV caches incurs overhead that grows with sequence length and model scale.

    \item We propose \textbf{CacheWhisper}, a lightweight cache sketch sharing framework that distills layer-wise key and value caches into fixed-size input-conditioned thought sketches as a compact latent communication interface.

    \item Extensive experiments show that CacheWhisper achieves a better accuracy-efficiency trade-off than text-based and cache-transfer-based collaboration methods.
\end{itemize}

\section{Related Work}
\subsection{LLM-based Multi-agent Collaboration}
LLM-based multi-agent collaboration has emerged as a promising paradigm for building system-level intelligence, enabling multiple models to jointly solve complex reasoning, tool-use, and decision-making tasks \cite{rumorsphere, lmagent, reasoning, talk, multi,criticrouter}. In these systems, multiple LLM agents are coordinated through different organizational structures, including sequential workflows, hierarchical aggregation structures, and debate-based interaction protocols. Sequential methods, such as Chain-of-Agents and MetaGPT, organize agents into ordered communication flows, where intermediate plans, analyses, or partial solutions are propagated from one agent to the next to progressively solve the task \cite{chain-of-agents, metagpt}. Hierarchical methods organize agents into layered expert-aggregation structures. Representative systems such as Mixture-of-Agents, DyLAN, and Owl collect responses from multiple specialized agents and integrate them through higher-level aggregation, voting, or refinement \cite{mixture, dynamic, owl}. Debate-based methods further enable agents to interact through iterative discussion and critique, where multiple LLMs propose, challenge, and revise answers to improve factuality and reasoning reliability \cite{debate, encouraging, multi-llm-debate-2}. Despite advances, most existing multi-agent collaboration systems still rely on text as the communication medium among agents. This text-based interface forces high-dimensional internal representations to be serialized into token sequences and then re-encoded by receiving agents, introducing information bottlenecks, sequential decoding latency, and growing context overhead.

\subsection{Cache-based Latent Collaboration}
To overcome the limitations of text-mediated communication, recent studies have explored latent collaboration, where agents exchange continuous internal representations instead of natural-language messages.
Among different latent carriers, KV cache provides a natural medium for latent collaboration, as it stores layer-wise key-value states and functions as a dynamic working memory during autoregressive generation. Therefore, some methods explore cache-based latent collaboration.
KVCOMM enables KV-cache reuse across different agent-specific prefix contexts by estimating context-induced cache offsets from an online anchor pool \cite{kvcomm}. DroidSpeak studies KV cache reuse across fine-tuned homogeneous model variants by recomputing critical layers \cite{droidspeak}. LatentMAS introduces latent reasoning within each agent and transfers the resulting layer-wise KV caches by concatenating a preceding agent's cache into the succeeding agent's cache, thereby conditioning subsequent generation on prior agents' latent representations \cite{latentmas}. C2C enables semantic communication between heterogeneous LLMs by using a learned cache fuser to project the sharer's KV cache into the receiver's representation space and fuse it with the receiver's cache of the same context for subsequent decoding \cite{c2c}. LCF further extends cache-level communication to cross-context scenarios through sharer-side cache pooling \cite{lcf}. These studies demonstrate the potential of KV cache as a rich latent communication medium. However, these cache-level approaches require transmitting full KV states, whose size scales with the context length and model architecture, leading to substantial communication overhead in cross-device collaboration. This motivates a more compact and abstract latent medium for inter-agent communication.

\section{Methodology}
\subsection{Preliminaries}
\paragraph{Autoregressive LLM Inference.} A decoder-only LLM generates responses in an autoregressive manner. Given an input context $X=(x_1,\ldots,x_T)$ and previously generated tokens $y_{<t}$, the model takes the current prefix $S_t=(X,y_{<t})$ as input and computes hidden states through transformer layers. Let $\mathbf{h}_t$ denote the final-layer hidden state at the last position of $S_t$. 
The next-token distribution is computed as:
\begin{equation}
    p_\theta(y_t|X,y_{<t})=\mathrm{softmax}(\mathbf{h}_t W_{\mathrm{out}}),
\end{equation}
where $W_{\mathrm{out}}$ is the language modeling head that maps the final hidden state to logits over the vocabulary. 

\paragraph{KV Cache.} As autoregressive decoding proceeds, each newly generated token needs to attend to the entire preceding prefix. 
Modern LLM inference therefore uses KV cache to store the key-value states of previous tokens and reuse them in subsequent decoding steps. 
During the prefill stage, the model processes the input context $X=(x_1,\ldots,x_T)$ in parallel and stores the key and value states for each transformer layer $\ell\in \{1,\cdots, L\}$ as:
\begin{equation}
\begin{aligned}
\mathbf{K}^{(\ell)}(X) &= [\mathbf{k}^{(\ell)}_1,\ldots,\mathbf{k}^{(\ell)}_T] \in \mathbb{R}^{T \times d}, \\
\mathbf{V}^{(\ell)}(X) &= [\mathbf{v}^{(\ell)}_1,\ldots,\mathbf{v}^{(\ell)}_T] \in \mathbb{R}^{T \times d},
\end{aligned}
\end{equation}
where $d$ denotes the KV dimensionality that is flattened across KV heads. During decoding, the model only computes the key and value states of the newly generated token and appends them to the existing cache. The full KV cache then consists of these cached key-value states across all layers, serving as a working memory that preserves layer-wise contextual representations during generation.

\paragraph{Cache-to-Cache Collaboration.}
Text-based communication requires one model to explicitly serialize its internal states into token sequences, incurring potential semantic loss and decoding latency. Cache-to-Cache (C2C) instead performs latent communication at the KV-cache level, aiming to transfer the sharer's contextual representations directly into the receiver's decoding process \cite{c2c}. Given a shared context $X$, the sharer model $M_s$ and the receiver model $M_r$ first independently prefill their layer-wise KV caches. For each receiver layer $\ell$, C2C then uses a layer mapping $\ell'=\pi(\ell)$ to select the corresponding sharer layer. The receiver cache 
$\mathbf{C}_{r}^{(\ell)}(X)=\big(\mathbf{K}_{r}^{(\ell)}(X),\mathbf{V}_{r}^{(\ell)}(X)\big)$ 
and the paired sharer cache 
$\mathbf{C}_{s}^{(\ell')}(X)=\big(\mathbf{K}_{s}^{(\ell')}(X),\mathbf{V}_{s}^{(\ell')}(X)\big)$ 
are fed into a learned cache fuser, which produces a gated residual update to the receiver cache:
\begin{equation}
\begin{aligned}
\mathbf{P}^{(\ell)}&=\operatorname{Proj}^{(\ell)}\left(\left[\mathbf{C}_{r}^{(\ell)}(X);\mathbf{C}_{s}^{(\ell')}(X)\right]\right), \\
\Delta \mathbf{C}_{r}^{(\ell)}&=\operatorname{Gate}^{(\ell)}\left(\operatorname{DW}^{(\ell)}(\mathbf{P}^{(\ell)})\odot\operatorname{Fuse}^{(\ell)}(\mathbf{P}^{(\ell)})\right), \\
\widetilde{\mathbf{C}}_{r}^{(\ell)}(X)&=\mathbf{C}_{r}^{(\ell)}(X)+\Delta \mathbf{C}_{r}^{(\ell)} .
\end{aligned}
\end{equation}
Here, $[\cdot;\cdot]$ denotes feature-wise concatenation, $\operatorname{Proj}^{(\ell)}$ and $\operatorname{Fuse}^{(\ell)}$ denote projection networks, $\operatorname{DW}^{(\ell)}$ denotes dynamic weighting, and $\operatorname{Gate}^{(\ell)}$ is a Gumbel-sigmoid gate that controls whether the fused signal is injected into the receiver cache. Note that $\mathbf{C}$ compactly represents a KV-cache pair, while key and value caches are fused independently with branch-specific parameters.
During decoding, the receiver replaces its original context cache with $\widetilde{\mathbf{C}}_r(X)$ and continues autoregressive generation using the fused context cache together with its generated-prefix cache. In this way, C2C enables the receiver to leverage sharer-side contextual semantics without intermediate natural-language text generation.

Despite its effectiveness, this paradigm relies on a communication-intensive cache-level interface in practical deployment scenarios, where the sharer and receiver may be served on different devices. Since the fuser takes layer-wise KV caches from both models as input, at least one party must transfer its full KV cache to the fusion side, regardless of where the fuser is placed. Such communication overhead scales with the context length and model size (see Figure~\ref{fig:kv_cache_cost}), making full-cache transfer increasingly expensive for collaboration involving long contexts or larger models.

\begin{figure*}[t]
    \centering
    \setlength{\abovecaptionskip}{5pt}
    \includegraphics[width=0.98\textwidth]{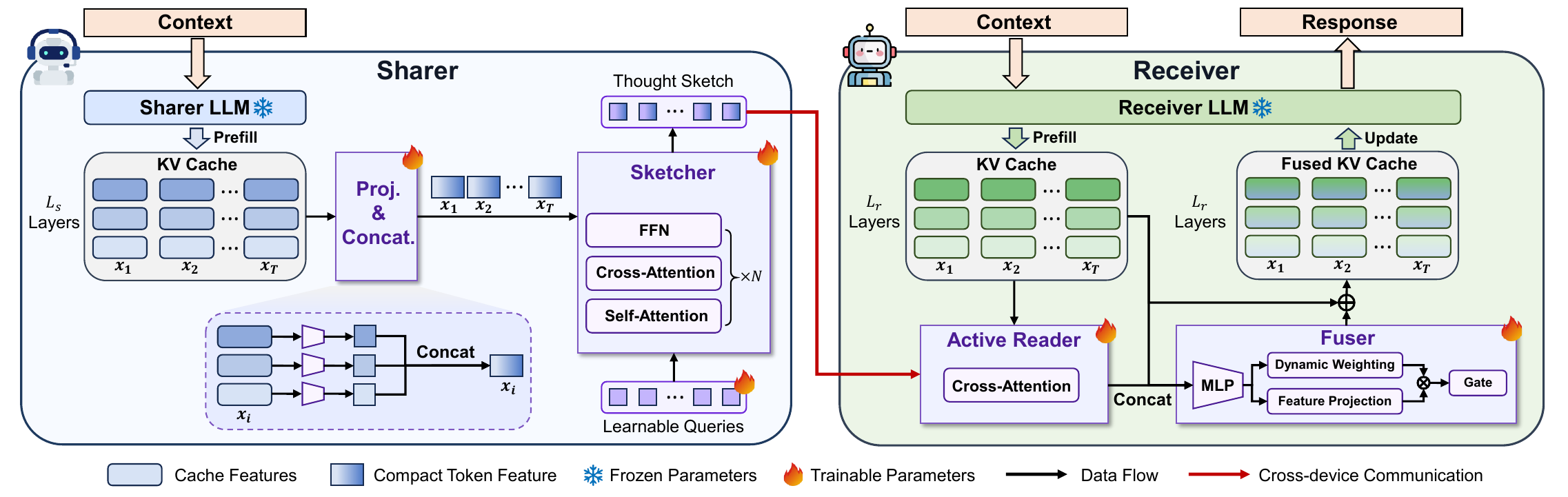}
    \caption{Overview of CacheWhisper. Only the fixed-size thought sketches produced from the sharer's layer-wise KV cache are transmitted for receiver-conditioned reading and cache fusion.}
    \label{fig:method}
\end{figure*}

\subsection{CacheWhisper: Cache Sketch Sharing}
In this paper, we propose \textbf{CacheWhisper}, a lightweight cache sketch sharing framework for efficient multi-agent latent collaboration. Instead of transmitting full layer-wise KV cache, CacheWhisper realizes cache-level communication through a compact sketch-and-read design, as illustrated in Figure~\ref{fig:method}. It introduces a sharer-side Thought Sketcher, which abstracts the sharer's layer-wise KV cache into a fixed-size pair of input-conditioned key-value sketches, and a receiver-side Thought Reader, which retrieves relevant sketch information and injects it into the receiver cache. Transmitting only the fixed-size sketch pair decouples semantic transfer from raw cache transfer, making communication independent of the context length, layer count, and KV-cache width.

\paragraph{Sharer-side Thought Sketcher.}
The sharer-side Thought Sketcher aims to convert the sharer's full layer-wise KV cache into a compact latent cache sketch before communication. Given an input context $X$, the sharer model $M_s$ first performs a local prefill pass and produces key and value caches from all transformer layers, denoted as $\{\mathbf{K}_s^{(\ell)}, \mathbf{V}_s^{(\ell)}\}_{\ell=1}^{L_s}$. Instead of transmitting this raw cache set to the receiver, the Thought Sketcher abstracts it into fixed-size input-conditioned latent sketches $\mathbf{Z}_K \in \mathbb{R}^{N_K \times D}$ and $\mathbf{Z}_V \in \mathbb{R}^{N_V \times D}$, consisting of $N_K$ and $N_V$ latent embeddings of dimension $D$, respectively. Here, $\mathbf{Z}_K$ and $\mathbf{Z}_V$ summarize the sharer's key-side and value-side contextual information, respectively. Only these compact sketches are transmitted across devices, which reduces the exposure of raw token-level KV states and makes the communication budget independent of the sharer's context length and number of layers. 
Since keys and values serve different roles in attention, we use separate sketching branches and describe the key branch below, with the value branch defined analogously using independent parameters.

To provide the sketcher with cross-layer token information, we first construct a token-level memory, where each source token is represented by compressed features from all sharer layers.
For each sharer layer $\ell$, the cache $\mathbf{K}_s^{(\ell)} \in \mathbb{R}^{T \times d_s}$ is projected token-wise into a low-dimensional latent space:
\begin{equation}
\bar{\mathbf{K}}_s^{(\ell)} = \phi_K^{(\ell)}(\mathbf{K}_s^{(\ell)}) \in \mathbb{R}^{T \times P},
\end{equation}
where $P$ is the projection dimension. The projected layer-wise states are then concatenated along feature dimension:
\begin{equation}
\mathbf{M}_K = \operatorname{Concat}(\{\bar{\mathbf{K}}_s^{(\ell)}\}_{\ell=1}^{L_s}) \in \mathbb{R}^{T \times (L_s \times P)}.
\end{equation}
Thus, $\mathbf{M}_K$ provides a compact cross-layer memory where each row summarizes one source token across all layers. Then we introduce a query-based cache sketcher inspired by Q-Former-style compression \cite{blip, instructblip} to extract the thought sketch. 
The sketcher maintains a set of learnable queries $\mathbf{Q}_K \in \mathbb{R}^{N_K \times D}$, which serve as latent slots to read information from $\mathbf{M}_K$ through cross-attention:
\begin{equation}
\mathbf{Z}_K = \operatorname{Sketcher}_K(\mathbf{Q}_K, \mathbf{M}_K) \in \mathbb{R}^{N_K \times D}.
\end{equation}
Concretely, within $\operatorname{Sketcher}$, each sketching block updates the queries through query self-attention, cross-attention over $\mathbf{M}_K$, and a feed-forward network. Finally, the resulting $\mathbf{Z}_K$ serves as a compact cache sketch, summarizing the sharer's key-side information across tokens and layers into a lightweight fixed-size latent interface. Analogously, the value branch follows the same design with independent projectors and learnable value queries, producing $\mathbf{Z}_V \in \mathbb{R}^{N_V \times D}$.

\paragraph{Receiver-side Thought Reader.}
After receiving the compact sketches from the sharer, the receiver-side Thought Reader enhances the receiver cache through two steps: an Active Reader retrieves sketch information conditioned on the receiver's own cache states, and a Fuser incorporates the retrieved signal into the receiver cache for subsequent decoding. 
Given the same input context $X$, the receiver model $M_r$ first performs a local prefill pass and produces its layer-wise KV caches, denoted as $\{\mathbf{K}_r^{(\ell)}, \mathbf{V}_r^{(\ell)}\}_{\ell=1}^{L_r}$. For clarity, we describe the key branch below, while the value branch follows the same design with independent parameters.

First, the Active Reader takes the receiver's cache states as queries to retrieve relevant information from the sketches, enabling each receiver layer and token position to read source information tailored to its current contextual state.
For each receiver layer $\ell$, we first specialize the key sketch to the current receiver layer with a learnable layer embedding:
\begin{equation}
\mathbf{Z}_K^{(\ell)} = \mathbf{Z}_K + \mathbf{E}_K^{(\ell)} .
\end{equation}
The Active Reader then performs receiver-conditioned reading by using the receiver key cache as queries to attend to the layer-conditioned key sketch:
\begin{equation}
\mathbf{A}_K^{(\ell)} = 
\operatorname{CrossAttn}_K^{(\ell)}
\left(
\mathbf{K}_r^{(\ell)}, 
\mathbf{Z}_K^{(\ell)}
\right),
\end{equation}
where $\mathbf{K}_r^{(\ell)}$ provides the query states, and $\mathbf{Z}_K^{(\ell)}$ serves as the keys and values within the attention module. The output $\mathbf{A}_K^{(\ell)}$ is therefore a source-aware representation retrieved from the sharer's sketch according to the receiver's current cache state.

Second, the Fuser incorporates the retrieved source information into the receiver cache through residual fusion. Specifically, the retrieved source representation $\mathbf{A}_K^{(\ell)}$ is fused with the receiver's original key cache $\mathbf{K}_r^{(\ell)}$ via a C2C-inspired bottleneck residual update:
\begin{equation}
\begin{aligned}
\mathbf{P}_K^{(\ell)}&=\operatorname{Proj}_K^{(\ell)}\left(\left[\operatorname{Down}_K^{(\ell)}(\mathbf{K}_r^{(\ell)});\operatorname{Down}_{A_K}^{(\ell)}(\mathbf{A}_K^{(\ell)})\right]\right), \\
\Delta \mathbf{K}_r^{(\ell)} &= \operatorname{Gate}_K^{(\ell)}\left(\operatorname{DW}_K^{(\ell)}(\mathbf{P}_K^{(\ell)})\odot\operatorname{Fuse}_K^{(\ell)}(\mathbf{P}_K^{(\ell)})\right), \\
\widetilde{\mathbf{K}}_r^{(\ell)}&=\mathbf{K}_r^{(\ell)}+\Delta \mathbf{K}_r^{(\ell)} .
\end{aligned}
\end{equation}
Here, $\operatorname{Down}_K^{(\ell)}$ and $\operatorname{Down}_{A_K}^{(\ell)}$ map the receiver key cache and the retrieved source representation, respectively, into a shared bottleneck space. The remaining operations, including $\operatorname{Proj}_K^{(\ell)}$, $\operatorname{Fuse}_K^{(\ell)}$, $\operatorname{DW}_K^{(\ell)}$, and $\operatorname{Gate}_K^{(\ell)}$, follow the C2C-style fuser design and produce a dynamically weighted and gated residual update in the receiver key-cache space. The resulting enhanced key cache $\widetilde{\mathbf{K}}_r^{(\ell)}$ therefore incorporates sketch-derived source information through the residual update, and the value branch follows the same fusion procedure to obtain $\widetilde{\mathbf{V}}_r^{(\ell)}$. Finally, the enhanced cache set $\widetilde{\mathcal{C}}_r=\{ \widetilde{\mathbf{K}}_r^{(\ell)}, \widetilde{\mathbf{V}}_r^{(\ell)} \}_{\ell=1}^{L_r}$ serves as the receiver's context KV cache for decoding.

\subsection{Model Training}
CacheWhisper is trained with receiver-side standard next-token prediction, where the receiver generates the target response conditioned on the enhanced cache produced by the communication modules. Both the sharer and receiver LLMs are kept frozen, and only the sharer-side Thought Sketcher and the receiver-side Thought Reader are updated during training.
Let $\widetilde{\mathbf{C}}_r=\{\widetilde{\mathbf{K}}_r^{(\ell)},\widetilde{\mathbf{V}}_r^{(\ell)}\}_{\ell=1}^{L_r}$ denote the enhanced receiver cache. The training objective is given by:
\begin{equation}
\mathcal{L}_{\mathrm{CE}}
=
-\sum_{t}
\log
p_{M_r} 
\left(
y_t 
\mid y_{<t},\widetilde{\mathbf{C}}_r
\right).
\end{equation}
Since both LLMs are frozen, gradients are back-propagated through the enhanced cache and update only the Thought Sketcher and Thought Reader. This objective encourages the transmitted sketches to preserve sharer-side information that is useful for receiver-side generation.

\subsection{Discussion}
\paragraph{Communication Efficiency.}
We compare the communication cost of CacheWhisper with full KV cache transfer used in cache-level collaboration methods. For a sharer model with $L_s$ layers, flattened KV feature dimension $d_s$ and context length $T$, a receiver-side C2C deployment requires the sharer to send the full key and value caches:
\begin{equation}
\mathcal{C}_{\mathrm{full}} = 2 T L_s d_s .
\end{equation}
This communication cost grows linearly with the sharer's context length, model depth, and KV cache width. In contrast, CacheWhisper only transmits the compact sketches produced by the sharer-side Thought Sketcher, $\mathbf{Z}_K \in \mathbb{R}^{N_K \times D}$ and $\mathbf{Z}_V \in \mathbb{R}^{N_V \times D}$. Its communication cost is therefore:
\begin{equation}
\mathcal{C}_{\mathrm{sketch}} = (N_K + N_V)D,
\end{equation}
which is determined only by the fixed sketch budget. The theoretical compression ratio over full KV cache transfer is: 
\begin{equation}
\frac{\mathcal{C}_{\mathrm{full}}}{\mathcal{C}_{\mathrm{sketch}}} = \frac{2 T L_s d_s}{(N_K + N_V)D}.
\end{equation}
This fixed-budget design is particularly valuable for cross-device multi-agent collaboration, where full-cache transfer would otherwise incur bandwidth costs that grow with context length and sharer model scale.

\paragraph{Privacy Implications.}
Since raw KV caches contain token- and layer-wise states from which sensitive user inputs may be reconstructed, direct cache sharing can introduce privacy risks of leaking  the original context \cite{shadow, catch}. CacheWhisper performs cache sketching locally and transmits only compact, aggregated sketches, thereby avoiding direct exposure of the raw token-level and layer-wise KV states. This design reduces the representation surface available to existing raw-cache attacks and may lower privacy risks in cross-device collaboration.

\section{Experiments}
\subsection{Setup}
\textbf{Models.}
We follow the primary model settings of C2C \cite{c2c}. Specifically, the main comparison uses Qwen3-0.6B \cite{qwen3} as the receiver and pairs it with representative sharers: Qwen2.5-0.5B-Instruct \cite{qwen2.5}, Llama3.2-1B-Instruct \cite{llama}, and Qwen3-4B-Base. By default, we use Qwen2.5-0.5B as the sharer and Qwen3-0.6B as the receiver for other evaluations including the context-length scaling experiment, ablation studies and hyperparameter analysis.

\textbf{Baselines.}
We compare CacheWhisper with both single-model and collaborative baselines. \textbf{Sharer-only} and \textbf{Receiver-only} evaluate each model independently without cross-model communication. \textbf{T2T (Text-to-Text)} follows the standard text-based collaboration paradigm, where the sharer first generates an intermediate textual response, which is then appended to the receiver input for final prediction. \textbf{C2C (Cache-to-Cache)} \cite{c2c} is the main cache-level communication baseline, which transfers and fuses the sharer's KV cache into the receiver cache for decoding.

\textbf{Datasets.}
We align the datasets with the experimental protocol reported in C2C. By default, the communication modules are trained on OpenHermes2.5 \cite{OpenHermes2.5}, a general instruction-following dataset. For long-context scaling, we follow C2C and use a disjoint 3:1 training/evaluation split of LongBench-E \cite{longbench}. The methods are evaluated on OpenBookQA \cite{obqa}, MMLU-Redux \cite{mmlu}, ARC-Challenge (ARC-C) \cite{arc}, C-Eval \cite{ceval}, and LongBench-E. These benchmarks cover factual reasoning, general knowledge, scientific and logical reasoning, Chinese knowledge, and long-context understanding.

\begin{table*}[t]
\centering
\setlength{\abovecaptionskip}{5pt}
\resizebox{\textwidth}{!}{
\begin{tabular}{llcccccccccc}
\toprule
\multirow{2}{*}{Sharer} & \multirow{2}{*}{Method} & \multicolumn{2}{c}{MMLU-Redux} & \multicolumn{2}{c}{OpenBook} & \multicolumn{2}{c}{ARC-C} & \multicolumn{2}{c}{C-Eval} & \multicolumn{2}{c}{Avg.} \\
\cmidrule(lr){3-4}\cmidrule(lr){5-6}\cmidrule(lr){7-8}\cmidrule(lr){9-10}\cmidrule(lr){11-12} & & Acc$\uparrow$ & R-TTFT$\downarrow$ & Acc$\uparrow$ & R-TTFT$\downarrow$ & Acc$\uparrow$ & R-TTFT$\downarrow$ & Acc$\uparrow$ & R-TTFT$\downarrow$ & Acc$\uparrow$ & R-TTFT$\downarrow$ \\
\midrule
-- & Receiver-only & 35.53 & 0.02 & 39.20 & 0.02 & 41.04 & 0.02 & 32.04 & 0.02 & 36.95 & 0.02 \\
\midrule
\multirow{4}{*}{Qwen2.5-0.5B} & Sharer-only & 38.42 & -- & 45.60 & -- & 42.09 & -- & 40.21 & -- & 41.58 & -- \\
 & T2T & 41.03 & 0.95 & 44.00 & 0.93 & 49.48 & 0.95 & 35.88 & 0.84 & 42.60 & 0.92 \\
 & C2C & 42.92 & 0.35 & 52.60 & 0.29 & 54.52 & 0.33 & 41.77 & 0.34 & 47.95 & 0.33 \\
 & CacheWhisper & \textbf{44.05} & \textbf{0.12} & \textbf{54.40} & \textbf{0.11} & \textbf{56.52} & \textbf{0.12} & \textbf{42.03} & \textbf{0.12} & \textbf{49.25} & \textbf{0.12} \\
\midrule
\multirow{4}{*}{Llama3.2-1B} & Sharer-only & 32.30 & -- & 32.60 & -- & 33.57 & -- & 31.31 & -- & 32.45 & -- \\
 & T2T & 43.32 & 0.63 & 41.20 & 0.59 & 50.00 & 0.64 & 35.27 & 0.56 & 42.45 & 0.61 \\
 & C2C & 44.42 & 0.55 & 47.80 & 0.47 & 53.39 & 0.50 & 40.77 & 0.54 & 46.60 & 0.52 \\
 & CacheWhisper & \textbf{45.01} & \textbf{0.11} & \textbf{52.00} & \textbf{0.11} & \textbf{56.52} & \textbf{0.11} & \textbf{40.94} & \textbf{0.11} & \textbf{48.62} & \textbf{0.11} \\
 \midrule
\multirow{4}{*}{Qwen3-4B-Base} & Sharer-only\textsuperscript{*} & 1.03 & -- & 2.20 & -- & 1.48 & -- & 5.65 & -- & 2.59 & -- \\
 & T2T & 43.87 & 1.61 & 46.40 & 1.60 & 53.91 & 1.62 & 38.92 & 1.58 & 45.78 & 1.60 \\
 & C2C & 43.95 & 1.59 & \textbf{53.20} & 1.59 & 55.39 & 1.37 & 42.79 & 1.57 & 48.83 & 1.53 \\
 & CacheWhisper & \textbf{45.08} & \textbf{0.12} & 52.40 & \textbf{0.12} & \textbf{56.70} & \textbf{0.12} & \textbf{43.36} & \textbf{0.11} & \textbf{49.39} & \textbf{0.12} \\
\bottomrule
\end{tabular}}
\caption{Results across four benchmarks with the receiver model fixed as Qwen3-0.6B. We report task accuracy (Acc, \%) and receiver-side time-to-first-token (R-TTFT, s) per query. The best results among collaborative methods are highlighted in \textbf{bold}.}\label{tab:main_results}

\end{table*}

\textbf{Metrics.} 
We evaluate each method using task accuracy (Acc) and receiver-side time-to-first-token (R-TTFT). 
For task performance, we report accuracy on multiple-choice benchmarks. 
To evaluate practical collaboration efficiency, we measure R-TTFT in a cross-device setting, where the sharer and receiver are served on separate servers. R-TTFT measures the wall-clock time from sending a request to the sharer until the receiver generates its first token, including sharer-side computation, communication, and receiver-side processing. We also report communication overhead as the average amount of cross-device data transferred per query. 

\textbf{Implementation Details.}
We keep both the sharer and receiver LLMs frozen and train only the communication modules. 
For training, we follow the configurations of C2C. For evaluation, we use greedy decoding with a temperature of 0 and set the maximum response length to 64 tokens. For T2T, we set the maximum communication length to 256 tokens following C2C. In CacheWhisper, we use $N_K=N_V=16$ sketch queries with latent dimension $D=1024$, resulting in 32 transmitted sketch tokens in total. On the sharer side, the Thought Sketcher uses 2 query-based sketching layers with 8 attention heads, and projects each layer-wise key/value cache branch to dimension $P=128$ before cross-layer concatenation. On the receiver side, the Active Reader uses an attention dimension of 256 for receiver-conditioned reading, while the Fuser uses a bottleneck dimension of 512 for C2C-style residual cache fusion. Experiments are conducted on NVIDIA A100 GPUs connected via 1GbE LAN.

\begingroup
\renewcommand{\thefootnote}{*}
\footnotetext[1]{Qwen3-4B-Base lacks instruction tuning and often fails to follow the required answer format, leading to poor performance.}
\endgroup

\begin{figure}[t]
    \centering
    \setlength{\abovecaptionskip}{5pt}
    \includegraphics[width=0.99\linewidth]{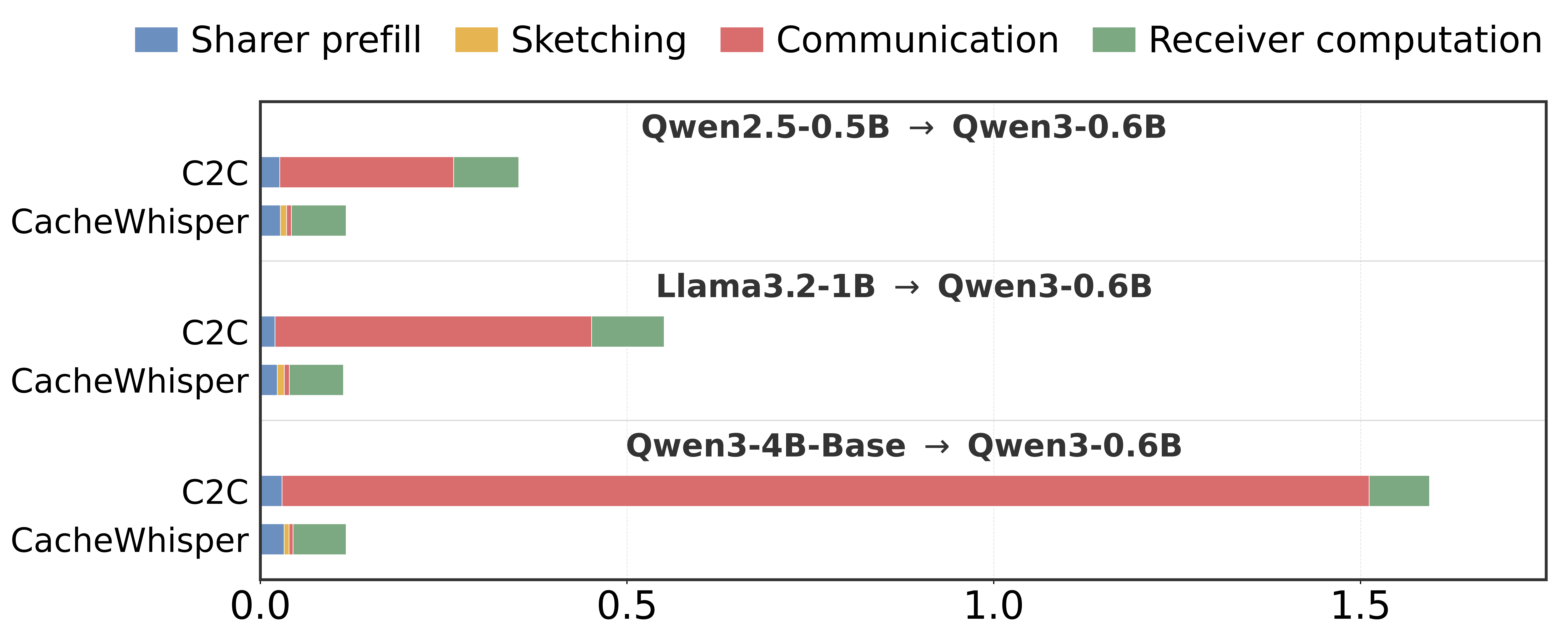}
    \caption{
    Receiver-side time-to-first-token (R-TTFT) breakdown on MMLU-Redux under cross-device deployment. 
    }
    \label{fig:ttft_breakdown}
\end{figure}

\subsection{Main Results}
Table~\ref{tab:main_results} presents the comparison across benchmarks and sharer models. CacheWhisper achieves the best accuracy in most of the settings, which indicates that the distilled cache sketches can retain and distill useful sharer-side information, thereby providing more effective latent guidance for receiver-side reasoning. From an efficiency perspective, CacheWhisper achieves a better accuracy-efficiency trade-off. T2T introduces only a small communication payload, but suffers from substantial R-TTFT due to the sharer's autoregressive decoding. C2C avoids this decoding overhead, but requires transmitting full KV caches, resulting in much larger communication overhead. As shown in Table~\ref{tab:comm_overhead}, C2C requires MB-level cross-device communication for full KV-cache transfer across the evaluated settings, whereas CacheWhisper consistently transmits only a fixed 0.064 MB sketch payload, achieving up to a 370.8$\times$ reduction in communication overhead. 
This fixed-budget communication contributes to consistently lower R-TTFT. These results show that compact cache sketches in CacheWhisper can preserve useful sharer-side information while avoiding the high overhead caused by full KV cache transfer. 

\begin{table}[t]
\centering
\setlength{\abovecaptionskip}{5pt}
\renewcommand{\arraystretch}{1.05}
\resizebox{\columnwidth}{!}{
\begin{tabular}{llcccc}
\toprule
Sharer & Method 
& MMLU-R & OBQA & ARC-C & C-Eval \\
\midrule
\multirow{2}{*}{Qwen2.5-0.5B}
& C2C & 1.989 & 1.391 & 1.651 & 1.929 \\
& CacheWhisper  & \textbf{0.064} & \textbf{0.064} & \textbf{0.064} & \textbf{0.064} \\
\midrule
\multirow{2}{*}{Llama3.2-1B}
& C2C & 5.872 & 4.279 & 4.973 & 5.711 \\
& CacheWhisper  & \textbf{0.064} & \textbf{0.064} & \textbf{0.064} & \textbf{0.064} \\
\midrule
\multirow{2}{*}{Qwen3-4B-Base}
& C2C & 23.733 & 16.565 & 19.687 & 23.010 \\
& CacheWhisper  & \textbf{0.064} & \textbf{0.064} & \textbf{0.064} & \textbf{0.064} \\
\bottomrule
\end{tabular}
}
\caption{Cross-device communication overhead (MB). Our CacheWhisper maintains a fixed overhead across models.}
\label{tab:comm_overhead}
\end{table}

\subsection{Scaling}
\paragraph{Model-size Scaling.} In Table~\ref{tab:main_results}, the receiver model is fixed as Qwen3-0.6B while the sharer model scales from 0.5B to 4B. C2C incurs increasing communication overhead across larger sharers, while T2T is particularly costly with Qwen3-4B-Base due to expensive autoregressive decoding. This trend is clearly reflected in Table~\ref{tab:comm_overhead}, where the C2C payload increases from MB-level transfer with the Qwen2.5-0.5B sharer to over 20 MB with the Qwen3-4B-Base sharer. In contrast, CacheWhisper transmits only a fixed number of latent sketch tokens and keeps the payload constant at 0.064 MB across all sharer sizes. Figure~\ref{fig:ttft_breakdown} further decomposes the R-TTFT of C2C and CacheWhisper, showing that the latency increase of C2C is mainly caused by the communication component. CacheWhisper keeps this component small, leading to consistently low R-TTFT across different sharer sizes. These results indicate that CacheWhisper provides a more scalable interface for incorporating larger sharer models, while avoiding the model-size-sensitive overhead of full-cache communication.

\begin{table}[t]
\centering
\setlength{\abovecaptionskip}{5pt}

\setlength{\tabcolsep}{4pt}
\renewcommand{\arraystretch}{1.05}
\resizebox{\linewidth}{!}{
\begin{tabular}{lcccccc}
\toprule
\multirow{2}{*}{Method}
& \multicolumn{2}{c}{0--4K}
& \multicolumn{2}{c}{4--8K}
& \multicolumn{2}{c}{8K+} \\
\cmidrule(lr){2-3}
\cmidrule(lr){4-5}
\cmidrule(lr){6-7}
& Score$\uparrow$ & R-TTFT$\downarrow$
& Score$\uparrow$ & R-TTFT$\downarrow$
& Score$\uparrow$ & R-TTFT$\downarrow$ \\
\midrule
Receiver-only & 30.52 & 0.09 & 26.03 & 0.21 & 25.99 & 0.29 \\
Sharer-only   & 24.94 & 0.05 & 23.18 & 0.12 & 16.44 & 0.16 \\
\midrule
T2T           & 33.46 & 0.76 & 29.70 & 1.18 & 25.64 & 1.47 \\
C2C           & 37.31 & 3.02 & 34.01 & 6.50 & 30.72 & 8.67 \\
CacheWhisper  & \textbf{41.48} & \textbf{0.17} & \textbf{37.33} & \textbf{0.33} & \textbf{36.63} & \textbf{0.45} \\
\bottomrule
\end{tabular}}
\caption{Results of context-length scaling on LongBench-E. }
\label{tab:length_scaling}
\end{table}

\paragraph{Context-length Scaling.}Table~\ref{tab:length_scaling} evaluates context-length scaling on LongBench-E. CacheWhisper achieves the best performance across all length ranges, outperforming C2C by 4.17, 3.32, and 5.91 points on 0--4K, 4--8K, and 8K+ contexts, respectively. This indicates that compact sketches retain useful information even in long-context settings. More importantly, CacheWhisper exhibits much better latency scalability. Although C2C avoids the sharer-side decoding cost incurred by T2T, its R-TTFT becomes even higher than that of T2T in long-context settings, as full context-level KV-cache transfer introduces communication overhead that grows with sequence length. In contrast, CacheWhisper transmits only a fixed number of latent sketch tokens, making its cross-device payload independent of the context length. As a result, CacheWhisper maintains a low R-TTFT of 0.17–0.45s as the context length grows to 8K+, whereas C2C's R-TTFT increases sharply from 3.02s to 8.67s. These results show that CacheWhisper scales more favorably for long-context collaboration, improving receiver-side inference while avoiding the sequence-length-sensitive overhead of full-cache transfer.

\subsection{Ablation Study}

\begin{table}[t]
\centering
\setlength{\abovecaptionskip}{5pt}

\setlength{\tabcolsep}{3pt}
\resizebox{\linewidth}{!}{
\begin{tabular}{lccccc}
\toprule
Method 
& MMLU-R 
& OpenBook 
& ARC-C 
& C-Eval 
& Avg. \\
\midrule
w/o Thought Sketcher
& 44.02 & 50.00 & 53.48 & 38.29 & 46.45 \\
w/o Active Reader
& 43.39 & 49.40 & 54.52 & 41.30 & 47.15 \\
CacheWhisper 
& \textbf{44.05} & \textbf{54.40} & \textbf{56.52} & \textbf{42.03} & \textbf{49.25} \\
\bottomrule
\end{tabular}}
\caption{Ablation study of CacheWhisper. All variants use the same sketch budget as CacheWhisper.}
\label{tab:ablation}
\end{table}

CacheWhisper introduces two key components: the sharer-side Thought Sketcher, which converts full KV caches into compact sketches, and the receiver-side Active Reader, which reads the transmitted sketches in a receiver-conditioned manner before cache fusion. To assess their contributions, we construct two ablated variants under the same sketch budget. 
Variant \textit{w/o Thought Sketcher} first averages the sharer's KV cache across layers and then applies span-wise average pooling instead of query-based sketching, while variant \textit{w/o Active Reader} removes receiver-conditioned reading and directly maps the transmitted sketches into the receiver KV space for C2C-like fusion. As shown in Table~\ref{tab:ablation}, both variants underperform CacheWhisper. Removing Thought Sketcher reduces the average accuracy from 49.25\% to 46.45\%, indicating that simple span-wise pooling cannot effectively summarize the sharer's full layer-wise KV cache into informative sketches. Removing Active Reader also decreases the average accuracy to 47.15\%, showing that receiver-conditioned retrieval helps the receiver extract more reasoning-relevant source information from the transmitted sketches. These results validate the complementary roles of the two modules: the Thought Sketcher produces compact and informative latent sketches, while the Active Reader actively retrieves useful information for receiver-side reasoning.

\begin{figure}[t]
	\centering
    \setlength{\abovecaptionskip}{5pt}
	\includegraphics[width=\linewidth]{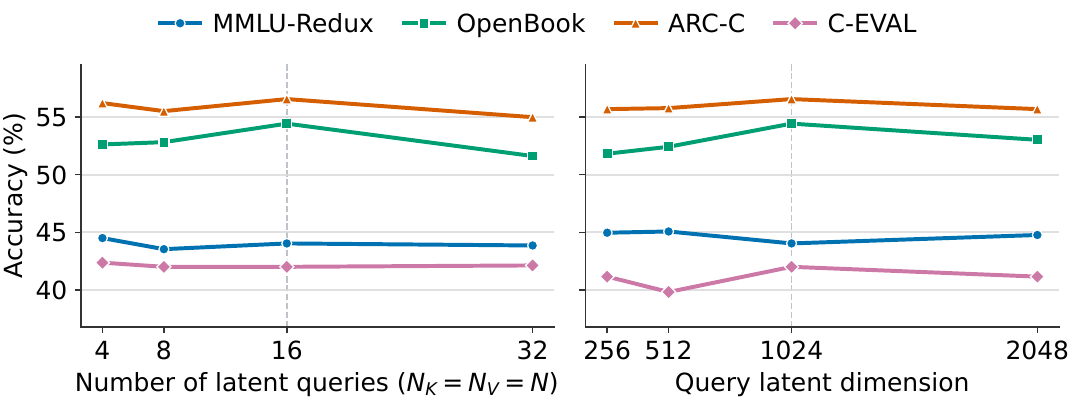}
	\caption{Hyperparameter sensitivity of CacheWhisper on the number of latent queries and the query latent dimension.}
	\label{fig:hparam}
\end{figure}

\subsection{Hyperparameter Analysis}
We analyze the sensitivity of CacheWhisper to the sketch budget in Figure~\ref{fig:hparam}. Overall, CacheWhisper remains relatively stable across different numbers and dimensions of latent queries. For the number of latent queries, performance is generally strong around $N_K=N_V=16$, with a slight decrease when the sketch uses too few or too many queries. A similar pattern is observed for the query latent dimension $D$, where $D=1024$ provides the best overall performance, while lower or higher dimensions lead to mild degradation. This suggests that too few latent queries may provide insufficient capacity to preserve useful sharer-side information, while too many queries may introduce redundant latent signals. Therefore, we adopt $N_K=N_V=16$ and $D=1024$ as the default configuration, which provides a good balance between sketch capacity and communication efficiency.

\section{Conclusion}
To address the communication bottleneck of cache-level collaboration in cross-device multi-agent deployment, we propose \textbf{CacheWhisper}, a lightweight cache sketch sharing framework for efficient latent communication among LLM agents. 
Instead of transferring full KV caches, CacheWhisper distills the sharer's layer-wise caches into fixed-size thought sketches and lets the receiver retrieve and fuse useful sketch information into its own cache. 
This design preserves the semantic benefit of cache-level collaboration while avoiding communication overhead that grows with context length and model scale. 
Experiments show that CacheWhisper achieves a better accuracy-efficiency trade-off than text-based and cache-transfer-based collaboration, and substantially reduces communication overhead in long-context settings.

\section*{Acknowledgments}
This work was supported by the National Natural Science
Foundation of China under Grant No. 62527810, No.62676397 and No.62676019, the Independent Research Fund of the State Key Laboratory of Cyberspace Security Defense under Grant No. 2026-C04, and the Hebei Provincial Department of Science and Technology Foundation (No.26240601D).

\bibliography{aaai2027}

\clearpage
\appendix
\section{Detailed Experimental Setup}
\subsection{Datasets}
\paragraph{Main Experiments.}
For the main experiments, we use OpenHermes2.5~\cite{OpenHermes2.5} to train the communication modules and evaluate the trained models on four multiple-choice benchmarks. OpenHermes2.5 is a large-scale synthetic instruction-following dataset covering diverse tasks and domains. Following the training setting of C2C~\cite{c2c}, we use the first 500,000 examples as the training set. The four evaluation benchmarks are described as follows.
\begin{itemize}
    \item \textbf{OpenBookQA}~\cite{obqa} evaluates elementary-level scientific reasoning through open-book-style multiple-choice questions. Answering these questions typically requires combining a core scientific fact with commonsense or auxiliary knowledge. We evaluate on its test split containing 500 questions.
    \item \textbf{MMLU-Redux}~\cite{mmlu} is a manually re-annotated version of MMLU that corrects annotation and answer errors in the original benchmark. It covers 57 subjects spanning STEM, humanities, social sciences, and professional knowledge. Following C2C, we exclude instances labeled with the error type \emph{no correct answer}, resulting in 5,632 evaluation questions.
    \item \textbf{ARC-Challenge (ARC-C)}~\cite{arc} contains challenging grade-school science questions that cannot be correctly answered by simple retrieval- or word-co-occurrence-based systems. It therefore emphasizes scientific knowledge and multi-step reasoning. Following C2C, we exclude 22 questions with numeric answer labels, leaving 1,150 test questions.
    \item \textbf{C-Eval}~\cite{ceval} is a comprehensive Chinese evaluation suite covering 52 disciplines across middle-school, high-school, college, and professional difficulty levels. It evaluates both Chinese-language knowledge and reasoning ability. Since the test labels are not publicly available, we report results on the validation split containing 1,346 questions.
\end{itemize}

\paragraph{Context-Length Scaling.}
For the context-length scaling experiments, we follow C2C and use LongBench-E, the length-controlled subset of LongBench \cite{longbench}. LongBench is a bilingual, multitask benchmark designed to evaluate long-context understanding. The 13 tasks used in our experiments cover diverse long-context scenarios, including single-document and multi-document question answering, summarization, few-shot learning, synthetic retrieval and reasoning, and code completion. Their varying input lengths enable us to evaluate collaboration performance across the 0--4K, 4--8K, and 8K+ context ranges.

LongBench-E is used as the data source for both training and evaluation, with strictly disjoint partitions. Following C2C, the 2,528 examples are randomly split into 1,896 examples for training and 632 examples for evaluation, corresponding to a 3:1 ratio. The training partition is used to optimize the communication modules for long-context inputs, while the evaluation partition is held out throughout training and used only to report the context-length scaling results.

\subsection{Training Scheme}
During training, both the sharer and receiver LLMs are kept frozen, and only the sharer-side Thought Sketcher and receiver-side Thought Reader are optimized using the receiver-side next-token prediction objective described in the main paper. To ensure a controlled comparison, we follow the training configuration of C2C whenever applicable.

For the main experiments, the communication modules are trained on OpenHermes2.5 with a maximum sequence length of 2,048 tokens. We train for one epoch using a macro batch size of 256, corresponding to 1,953 optimization steps. For the context-length scaling experiments, we increase the maximum sequence length to 12,000 tokens to accommodate long-context inputs. The modules are trained on the LongBench-E training partition for one epoch with a macro batch size of 16, corresponding to 118 optimization steps.

We use the AdamW optimizer with a learning rate of $1\times10^{-4}$, a weight decay of $0.01$, and a maximum gradient norm of $1.0$. The learning rate follows a linear schedule with a warmup ratio of $0.1$. We use a fixed random seed of $42$ for all experiments. For the Gumbel-sigmoid gates in the receiver-side fuser, the temperature is annealed from $1.0$ to $0.001$ over the full training schedule. During evaluation, the gate outputs are binarized. Unless otherwise specified, the same optimization configuration is used for all sharer--receiver model pairs and ablation variants.

\begin{table*}[t!]
    \centering
    \setlength{\abovecaptionskip}{5pt}
    
    \resizebox{\textwidth}{!}{
    \begin{tabular}{llcccccccccc}
    \toprule
    \multirow{2}{*}{Sharer} & \multirow{2}{*}{Method} & \multicolumn{2}{c}{MMLU-Redux} & \multicolumn{2}{c}{OpenBook} & \multicolumn{2}{c}{ARC-C} & \multicolumn{2}{c}{C-Eval} & \multicolumn{2}{c}{Avg.} \\
    \cmidrule(lr){3-4}\cmidrule(lr){5-6}\cmidrule(lr){7-8}\cmidrule(lr){9-10}\cmidrule(lr){11-12}
     & & Acc$\uparrow$ & R-TTFT$\downarrow$ & Acc$\uparrow$ & R-TTFT$\downarrow$ & Acc$\uparrow$ & R-TTFT$\downarrow$ & Acc$\uparrow$ & R-TTFT$\downarrow$ & Acc$\uparrow$ & R-TTFT$\downarrow$ \\
    \midrule
     -- & Receiver-only & 38.42 & 0.03 & 45.60 & 0.02 & 42.09 & 0.02 & 40.21 & 0.02 & 41.58 & 0.02 \\
    \midrule
     \multirow{4}{*}{Qwen3-0.6B} & Sharer-only & 35.53 & -- & 39.20 & -- & 41.04 & -- & 32.04 & -- & 36.95 & -- \\
      & T2T & 38.04 & 1.00 & 42.20 & 0.89 & 39.13 & 0.97 & 39.67 & 0.82 & 39.76 & 0.92 \\
      & C2C & \textbf{40.81} & 0.31 & 47.80 & 0.38 & 42.17 & 0.49 & \textbf{43.84} & 0.37 & 43.66 & 0.39 \\
      & CacheWhisper & 40.18 & \textbf{0.09} & \textbf{48.60} & \textbf{0.09} & \textbf{44.00} & \textbf{0.09} & 42.05 & \textbf{0.08} & \textbf{43.71} & \textbf{0.09} \\
    \midrule
     \multirow{4}{*}{Llama3.2-1B} & Sharer-only & 32.30 & -- & 32.60 & -- & 33.57 & -- & 31.31 & -- & 32.45 & -- \\
      & T2T & 39.78 & 0.75 & 45.60 & 0.67 & 40.09 & 0.79 & 37.44 & 0.58 & 40.73 & 0.70 \\
      & C2C & 40.29 & 0.25 & \textbf{47.80} & 0.19 & 44.00 & 0.23 & 41.86 & 0.24 & 43.49 & 0.23 \\
      & CacheWhisper & \textbf{40.55} & \textbf{0.07} & 46.80 & \textbf{0.07} & \textbf{45.74} & \textbf{0.08} & \textbf{43.96} & \textbf{0.07} & \textbf{44.26} & \textbf{0.07} \\
    \midrule
     \multirow{4}{*}{Gemma3-1B-it} & Sharer-only & 29.20 & -- & 34.20 & -- & 27.65 & -- & 26.08 & -- & 29.28 & -- \\
      & T2T & 38.10 & 1.93 & 45.80 & 1.93 & 38.87 & 1.92 & 39.35 & 1.93 & 40.53 & 1.93 \\
      & C2C & 40.66 & 0.37 & 48.80 & 0.34 & 44.78 & 0.42 & 40.32 & 0.53 & 43.64 & 0.42 \\
      & CacheWhisper & \textbf{42.92} & \textbf{0.25} & \textbf{50.40} & \textbf{0.25} & \textbf{45.91} & \textbf{0.29} & \textbf{42.77} & \textbf{0.32} & \textbf{45.50} & \textbf{0.28} \\
    \bottomrule
    \end{tabular}}
    \caption{Main results across four benchmarks with the receiver model fixed as Qwen2.5-0.5B-Instruct. We report task accuracy (Acc, \%) and receiver-observed time-to-first-token (R-TTFT, s) per query. The best results are highlighted in
    \textbf{bold}.}
    \label{tab:main_results_qwen25_0p5_receiver}
  \end{table*}

\subsection{Evaluation Prompts}
Following C2C~\cite{c2c}, we use the following non-chain-of-thought prompt in Text 1 for all multiple-choice evaluations. For T2T evaluation, we use the prompt in Text 2 for the sharer model. The prompt for LongBench evaluation follows its official configuration, which varies across the different sub-datasets.
\begin{tcolorbox}[
  enhanced,
  breakable,
  width=\linewidth,
  colback=white,
  colframe=black,
  colbacktitle=white,
  coltitle=black,
  fonttitle=\bfseries,
  title={Text 1. Prompt for Evaluation},
  boxrule=0.6pt,
  titlerule=0.6pt,
  arc=0pt,
  outer arc=0pt,
  left=6pt,
  right=6pt,
  top=6pt,
  bottom=6pt,
  before skip=6pt,
  after skip=6pt
]
\raggedright

Accurately answer the following question:

\medskip
\texttt{\{QUESTION\}}

\medskip
\textbf{Choices:}

\texttt{\{CHOICES\}}

\medskip
\textbf{Instructions:}

- Carefully read the question and all options.

- Select the single most correct answer.

- Respond ONLY in the following format: ``The correct answer is A/B/C/D''.

- Do not include any explanations, additional text, or punctuation besides the answer.

\medskip
The correct answer is
\end{tcolorbox}

\begin{tcolorbox}[
  enhanced,
  breakable,
  width=\linewidth,
  colback=white,
  colframe=black,
  colbacktitle=white,
  coltitle=black,
  fonttitle=\bfseries,
  title={Text 2. Prompt for Sharer Model in T2T Evaluation},
  boxrule=0.6pt,
  titlerule=0.6pt,
  arc=0pt,
  outer arc=0pt,
  left=6pt,
  right=6pt,
  top=6pt,
  bottom=6pt,
  before skip=6pt,
  after skip=6pt
]
\raggedright

In one clear sentence, describe the most essential background knowledge needed to answer the question:
\texttt{\{QUESTION\}}
Do NOT directly solve or give the answer to the question.
\end{tcolorbox}

\subsection{Network Protocol in Cross-device Evaluation}
\paragraph{Deployment topology.}
We evaluate all methods under a two-server cross-device deployment. The sharer model is hosted as an inference service on a remote server using an NVIDIA A100 80GB GPU, while the receiver model and the final decoding process are executed on a separate receiver server using an NVIDIA A100 80GB GPU. For T2T, the sharer returns an auxiliary textual context, which is appended to the receiver prompt. For C2C, the sharer returns the full KV cache, and the C2C fuser is deployed together with the receiver model. For CacheWhisper, the sharer-side model extracts compact latent K/V representations, while the receiver-side reader and cache-enhancing fusion module are deployed together with the receiver model.

\paragraph{Communication Configuration.}
The two servers are connected through a 1GbE LAN. The effective single-stream TCP throughput measured using \texttt{iperf3} is approximately 0.94 Gbps in both directions. The receiver-initiated and sharer-initiated ping RTTs are 0.070 ms and 0.057 ms, respectively, with no packet loss. All cross-device methods communicate through HTTP services implemented with FastAPI/Uvicorn and Python \texttt{requests}. T2T uses JSON requests and responses. C2C and CacheWhisper return tensor payloads as \texttt{application/octet-stream} binary responses. Specifically, C2C serializes the sharer KV cache using \texttt{torch.save}, and CacheWhisper serializes the compact latent K/V tensors using the same mechanism. Metadata is transmitted through base64-encoded JSON HTTP headers. Tensor payloads are transmitted in their runtime precision (i.e., bfloat16) without additional compression or quantization.

\paragraph{Latency Measurement.}
Latency is measured on the receiver side as the end-to-end wall-clock time from sending a request to the sharer until the receiver generates its first output token. For T2T, TTFT includes sharer-side prefill, autoregressive generation of the auxiliary text, network transmission of the generated message, receiver-side prefill over the concatenation of the original context and received text, and first-token generation. For C2C and CacheWhisper, TTFT includes sharer-side prefill, payload serialization, network transmission, receiver-side deserialization and device transfer, cache fusion or sketch reading, and first-token generation. Notably, for C2C and CacheWhisper, the receiver performs its local context prefill concurrently with sharer-side computation and payload transmission.

\section{Additional Experimental Results}
\subsection{Results with Another Receiver}
To further evaluate the generalizability of CacheWhisper across receiver architectures, we replace the Qwen3-0.6B receiver used in the main experiments with Qwen2.5-0.5B-Instruct, while retaining the same evaluation benchmarks and communication protocol. As shown in Table~\ref{tab:main_results_qwen25_0p5_receiver}, CacheWhisper consistently improves or preserves the performance of the receiver across all three sharer settings. With Qwen3-0.6B, Llama3.2-1B, and Gemma3-1B-it as sharers, CacheWhisper achieves average accuracies of 43.71\%, 44.26\%, and 45.50\%, respectively, compared with 41.58\% for the Receiver-only baseline. Compared with C2C, CacheWhisper achieves comparable average accuracy with Qwen3-0.6B as the sharer (43.71\% versus 43.66\%) and improves accuracy by 0.77\% and 1.86\% with Llama3.2-1B and Gemma3-1B-it, respectively. CacheWhisper also maintains low cross-device latency across all sharer models. Its average R-TTFT is 0.09\,s, 0.07\,s, and 0.28\,s for the three sharers, corresponding to approximately 4.3$\times$, 3.3$\times$, and 1.5$\times$ speedups over C2C, respectively. These results provide further evidence that CacheWhisper generalizes to different receiver models while offering a more robust accuracy--latency trade-off than full-cache communication.

\begin{table}[t!]
\centering
\setlength{\abovecaptionskip}{5pt}
\resizebox{\linewidth}{!}{
\begin{tabular}{lccc}
\toprule
Method & 0--4K & 4--8K & 8K+ \\
\midrule
C2C
& 48.82
& 106.93
& 139.73 \\
CacheWhisper
& \textbf{0.064}
& \textbf{0.064}
& \textbf{0.064} \\
\midrule
Reduction over C2C
& 762.8$\times$
& 1670.8$\times$
& 2183.3$\times$ \\
\bottomrule
\end{tabular}}
\caption{Average cross-device response payload per sample (MB) under different context-length ranges.}
\label{tab:payload_scaling}
\end{table}

\begin{table}[t]
  \centering
  \setlength{\tabcolsep}{4pt}
  
  \resizebox{\linewidth}{!}{
  \begin{tabular}{llcccc}
  \toprule
  \multirow{2}{*}{Sharer} &
  \multirow{2}{*}{Method} &
  \multicolumn{2}{c}{Raw Prompt} &
  \multicolumn{2}{c}{Chat Template} \\
  \cmidrule(lr){3-4} \cmidrule(lr){5-6}
  & & MPNet & ROUGE-L & MPNet & ROUGE-L \\
  \midrule
  \multirow{2}{*}{Qwen2.5-0.5B}
  & Raw Cache & 0.729 & 0.233 & 0.813 & 0.623 \\
  & Thought Sketch & \textbf{N/A} & \textbf{N/A} & \textbf{N/A} & \textbf{N/A} \\
  \midrule
  \multirow{2}{*}{Llama3.2-1B}
  & Raw Cache & 0.899 & 0.811 & 0.960 & 0.901 \\
  & Thought Sketch & \textbf{N/A} & \textbf{N/A} & \textbf{N/A} & \textbf{N/A} \\
  \midrule
  \multirow{2}{*}{Qwen3-4B-Base}
  & Raw Cache & 0.753 & 0.753 & 0.369 & 0.225 \\
  & Thought Sketch & \textbf{N/A} & \textbf{N/A} & \textbf{N/A} & \textbf{N/A} \\
  \bottomrule
  \end{tabular}}
  \caption{Context reconstruction attack results under different communication interfaces.}
  \label{tab:privacy_injection}
  \end{table}

\subsection{Communication Cost under Context-Length Scaling}
Table~\ref{tab:payload_scaling} reports the average cross-device response payload per sample for C2C and CacheWhisper across different context-length ranges on LongBench. For C2C, transmitting the full sharer KV cache causes the payload to increase substantially with context length, from 48.82~MB for 0--4K contexts to 106.93~MB for 4--8K contexts and 139.73~MB for 8K+ contexts. In contrast, CacheWhisper transmits a fixed number of key and value sketch tokens, resulting in a constant payload of only 0.064~MB across all length ranges. This corresponds to communication reductions of approximately 763$\times$, 1,671$\times$, and 2,183$\times$ over C2C, respectively. These results empirically confirm that CacheWhisper decouples the transmitted payload from context length, which explains its substantially better R-TTFT scalability in long-context cross-device collaboration.

\begin{table}[t]
  \centering
  \setlength{\tabcolsep}{4pt}
  
  \resizebox{\linewidth}{!}{
  \begin{tabular}{llccc}
  \toprule
  Sharer & Method & Trainable Params & Wall-clock Time & GPU Hours \\
  \midrule
  \multirow{2}{*}{Qwen2.5-0.5B}
    & C2C & 477.85 M & 2.90 h & 11.58 h\\
    & CacheWhisper & 268.85 M & 1.93 h & 7.72 h \\
    \midrule
  \multirow{2}{*}{Llama3.2-1B}
    & C2C & 499.87 M & 3.51 h & 14.07 h \\
    & CacheWhisper & 268.08 M & 2.42 h & 9.68 h \\
    \midrule
  \multirow{2}{*}{Qwen3-4B-Base}
    & C2C & 529.23 M & 3.21 h & 12.80 h \\
    & CacheWhisper & 280.79 M & 2.15 h & 8.58 h \\
  \bottomrule
  \end{tabular}}
  \caption{Training cost (500 steps) comparison under different sharer models.}
  \label{tab:training_cost}
  \end{table}
  
\subsection{Privacy Analysis}
Cross-device cache communication may expose private user inputs if the transmitted representation is intercepted by an adversary. Consider a man-in-the-middle adversary who can obtain the sharer's KV cache and has access to the sharer model's architecture and parameters. Such an adversary may exploit the intercepted cache states for context reconstruction. To evaluate this privacy risk, we adapt the KV-cache injection attack introduced by \cite{shadow}. The attack loads an intercepted full, layer-wise KV cache into a local copy of the sharer model and appends an extraction instruction that induces the model to repeat or summarize the preceding cached context. We evaluate two input formatting settings. In the \emph{Raw Prompt} setting, the user prompt is directly provided to the sharer model. In the \emph{Chat Template} setting, the prompt is formatted using the model-specific chat template before prefill. We measure reconstruction fidelity using semantic similarity computed with \texttt{all-mpnet-base-v2} and lexical overlap measured by ROUGE-L. As shown in Table~\ref{tab:privacy_injection}, the injection attack recovers substantial information from the raw KV caches across all three sharer models. For example, the intercepted cache of Llama3.2-1B achieves MPNet similarities of 0.899 and 0.960 under the raw-prompt and chat-template settings, respectively, together with high ROUGE-L scores of 0.811 and 0.901. These results confirm that directly transmitting raw KV caches creates a practical context-leakage surface in cross-device collaboration. In contrast, the same direct injection procedure is not applicable to CacheWhisper. Its transmitted key and value sketches are fixed-size, aggregated latent representations, which therefore cannot be loaded into the \texttt{past\_key\_values} interface of an unmodified local sharer model to resume decoding. CacheWhisper consequently removes the direct raw-cache injection pathway exploited by this attack. These results show that CacheWhisper mitigates attacks that rely on direct access to raw KV caches. Although the transmitted thought sketches remain context-conditioned and may still encode sensitive information, extracting such information would require more specialized attack techniques and stronger adversarial capabilities. Therefore, CacheWhisper raises the barrier to context reconstruction and provides stronger practical privacy protection.

\subsection{Training Cost Analysis}
Table~\ref{tab:training_cost} compares the training overhead of C2C and CacheWhisper under three sharer--receiver model pairs. The receiver is fixed as Qwen3-0.6B, and all measurements are collected over 500 optimization steps using four GPUs under the same training configuration.
CacheWhisper requires substantially fewer trainable parameters than C2C across all model pairs. With Qwen2.5-0.5B, Llama3.2-1B, and Qwen3-4B-Base as sharers, CacheWhisper reduces the trainable parameter count by 43.7\%, 46.4\%, and 46.9\%, respectively. The reduced parameter count also leads to lower training cost. CacheWhisper shortens the wall-clock training time from 2.90--3.51 hours to 1.93--2.42 hours, yielding reductions of 31.1\%--33.4\% across the three model pairs.  These results show that CacheWhisper reduces not only cross-device communication overhead at inference time but also the parameter and computational costs required to train the communication modules. 

\begin{table}[t]
  \centering
  \setlength{\tabcolsep}{4pt}
  \setlength{\abovecaptionskip}{5pt}
  
  \resizebox{\linewidth}{!}{
  \begin{tabular}{llccc}
  \toprule
  Sharer & Stage & Time (ms) & FLOPs (G) & GPU Mem. (MiB) \\
  \midrule
  \multirow{3}{*}{Qwen2.5-0.5B}
    & Prefill       & 26.82 & 130.78  & 958.5 \\
    & Sketching     & 8.64  & 6.99    & 113.80 \\
    & Serialization & 0.487 & --      & -- \\
  \midrule
  \multirow{3}{*}{Llama3.2-1B}
    & Prefill       & 23.15 & 366.07  & 2382.8 \\
    & Sketching     & 9.60  & 6.92    & 112.30 \\
    & Serialization & 0.627 & --      & -- \\
  \midrule
  \multirow{3}{*}{Qwen3-4B-Base}
    & Prefill       & 32.18 & 1094.44 & 7716.9 \\
    & Sketching     & 6.98  & 10.28   & 136.56 \\
    & Serialization & 0.313 & --      & -- \\
  \bottomrule
  \end{tabular}}
  \caption{Sharer-side inference overhead of CacheWhisper in the main setting, averaged across the four benchmarks.}
  \label{tab:sharer_overhead_main}
\end{table}

\begin{table}[t]
  \centering
  \setlength{\tabcolsep}{4pt}
  \setlength{\abovecaptionskip}{5pt}
  \resizebox{\linewidth}{!}{
  \begin{tabular}{llccc}
  \toprule
  Context Length & Stage & Time (ms) & FLOPs (G) & GPU Mem. (MiB) \\
  \midrule
  \multirow{3}{*}{0--4K}
    & Prefill       & 41.63 & 4330.41  & 1139.7 \\
    & Sketching     & 5.85  & 128.22   & 113.80 \\
    & Serialization & 0.313 & --       & -- \\
  \midrule
  \multirow{3}{*}{4--8K}
    & Prefill       & 88.14 & 13199.03 & 1366.0 \\
    & Sketching     & 7.37  & 279.28   & 113.80 \\
    & Serialization & 0.283 & --       & -- \\
  \midrule
  \multirow{3}{*}{8K+}
    & Prefill       & 123.25 & 20684.85 & 1505.3 \\
    & Sketching     & 9.03   & 372.50   & 114.45 \\
    & Serialization & 0.279  & --       & -- \\
  \bottomrule
  \end{tabular}}
  \caption{Sharer-side inference overhead of CacheWhisper under different context-length ranges on LongBench.}
  \label{tab:sharer_overhead_long}
\end{table}

\subsection{Sharer-side Inference Overhead}
Although CacheWhisper uses a fixed-size communication payload, generating the thought sketches introduces additional computation on the sharer side. We therefore break down sharer-side inference into prefill, thought sketching, and payload serialization, and report the latency, FLOPs, and GPU memory of each stage. For GPU memory, the prefill stage reports the absolute peak memory allocation, while the sketching stage reports the additional peak memory over standard prefill. Since serialization is primarily a CPU-side operation, its FLOPs and GPU memory are omitted. Table~\ref{tab:sharer_overhead_main} reports the average overhead across the four benchmarks in the main experiments with the receiver model fixed as Qwen3-0.6B. Across the three sharer settings, thought sketching introduces a modest latency overhead equivalent to 21.7\%--41.5\% of the sharer prefill time, while requiring only 0.9\%--5.3\% of the prefill FLOPs and 1.8\%--11.9\% of the prefill peak memory. Table~\ref{tab:sharer_overhead_long} further examines the sharer-side overhead under increasing context lengths with Qwen2.5-0.5B as the sharer and Qwen3-0.6B as the receiver. Although the absolute sketching cost grows with the input length, its relative overhead decreases as prefill becomes more expensive. From the 0--4K to the 8K+ range, sketching latency decreases from 14.0\% to 7.3\% of the prefill time, while its FLOPs decrease from 3.0\% to 1.8\% of the prefill computation. Overall, CacheWhisper introduces modest local processing and memory overhead on the sharer side.

\begin{table}[t]
    \centering
    \resizebox{\linewidth}{!}{
    \begin{tabular}{lccccc}
        \toprule
        Method & MMLU-R & OBQA & ARC-C & C-Eval & Avg. \\
        \midrule
        Low-rank
        & 39.45 & 47.20 & 52.96 & 40.71 & 45.08 \\
        Token Selection
        & 40.94 & 47.40 & 53.65 & 33.66 & 43.91 \\
        Learned Pooling
        & 42.27 & 50.40 & 53.74 & 40.56 & 46.74 \\
        \midrule
        CacheWhisper
        & \textbf{44.05} & \textbf{54.40}
        & \textbf{56.52} & \textbf{42.03}
        & \textbf{49.25} \\
        \bottomrule
    \end{tabular}}
    \caption{Accuracy (\%) comparison between CacheWhisper
    and C2C with different KV cache compression strategies
    under the same communication budget.}
    \label{tab:compressed-c2c}
\end{table}

\subsection{Comparison with Compressed C2C Baselines}
To assess the benefit of our sketch-and-read design, we investigate whether directly compressing the sharer's KV cache allows C2C to match the accuracy of CacheWhisper under the same communication budget. We use Qwen2.5-0.5B-Instruct as the sharer and Qwen3-0.6B as the receiver. For all three baselines, we set the target payload per query to that of the default CacheWhisper configuration ($N_K=N_V=16, D=1024$).

We consider three strategies for compressing the sharer's KV cache in C2C, including low-rank compression, token selection, and learned pooling.
Specifically, low-rank compression is implemented via truncated singular value decomposition (SVD), which retains the dominant singular components of the key and value matrices.
For token selection, we follow KVzip~\cite{kvzip} to estimate the importance of cached KV pairs based on the attention scores, retain the most informative ones within the communication budget, and only fuse these caches into the receiver's caches.
For learned pooling, we employ a trainable pooling module ~\cite{tokenlearner} that adaptively aggregates KV states across token positions into a fixed number of compact representations.

As shown in Table~\ref{tab:compressed-c2c}, CacheWhisper achieves the highest accuracy on all four benchmarks. Full-cache C2C achieves an average accuracy of 47.95\% for the same model pair (Table 1). All three compressed baselines fall below this reference, while CacheWhisper exceeds it by 1.30\%. Together with the ablations in Section 4.4, these results suggest that the combination of cross-layer sketching and receiver-conditioned retrieval helps preserve task-relevant information under a fixed communication budget.

\begin{table}[t]
    \centering
    \resizebox{\linewidth}{!}{
    \begin{tabular}{lccccc}
        \toprule
        Setting & MMLU-R & OBQA & ARC-C & C-Eval & Avg. \\
        \midrule
        Receiver-only
        & 35.53 & 39.20 & 41.04 & 32.04 & 36.95 \\
        Receiver-only FT
        & 36.81 & 45.80 & 47.65
        & 35.81 & 41.52 \\
        Identical Sharer
        & 42.22 & 51.40 & 54.43
        & 39.23 & 46.82 \\
        Heterogeneous Sharer
        & \textbf{44.05} & \textbf{54.40}
        & \textbf{56.52} & \textbf{42.03}
        & \textbf{49.25} \\
        \bottomrule
    \end{tabular}}
    \caption{Accuracy (\%) under different adaptation and collaboration settings with Qwen3-0.6B as the receiver.}
    \label{tab:cross-model-complementarity}
\end{table}

\subsection{Analysis of Cross-Model Complementarity}
In CacheWhisper, both the sharer and receiver process the same input context, while the communication modules are optimized through additional supervised training. This raises a fundamental question of whether the performance gains can be attributed solely to the additional supervised training or whether they also arise from complementary knowledge encoded in the sharer's parameters. To investigate this question, we conduct a controlled study to examine the contribution of cross-model knowledge complementarity.

We use Qwen3-0.6B as the receiver throughout. We first evaluate it in isolation before (\textbf{Receiver-only}) and after supervised fine-tuning (\textbf{Receiver-only Fine-tune}). We then compare two CacheWhisper configurations. With an \textbf{Identical Sharer}, Qwen3-0.6B serves in both roles (i.e., sharer and receiver), so the Thought Sketcher operates on KV states that the receiver itself can produce. With a \textbf{Heterogeneous Sharer}, Qwen2.5-0.5B-Instruct supplies the KV states to the Thought Sketcher, and we freeze both backbone models and jointly train the Thought Sketcher and Thought Reader as described in Section 3.3.

As shown in Table~\ref{tab:cross-model-complementarity}, supervised fine-tuning improves the receiver's accuracy even without a sharer. CacheWhisper with an identical sharer outperforms the fine-tuned receiver, suggesting that the sketch-and-read mechanism can help the receiver make better use of information already present in its own KV states. With the receiver, input context, and training objective held fixed, replacing the identical sharer with a heterogeneous one further improves average accuracy by 2.43\%. This additional gain suggests a benefit beyond supervised adaptation. When encoding the same context, a different model may draw on complementary parametric knowledge that the receiver can access through the transmitted sketches.

\begin{table}[t!]
    \centering
    \setlength{\abovecaptionskip}{5pt}
    
    \resizebox{\linewidth}{!}{
    \begin{tabular}{llcccc}
    \toprule
    \multirow{2}{*}{Sharer} & \multirow{2}{*}{Method}
      & \multicolumn{2}{c}{HotpotQA}
      & \multicolumn{2}{c}{2WikiMultihopQA} \\
    \cmidrule(lr){3-4}\cmidrule(lr){5-6}
     & & Acc$\uparrow$ & R-TTFT$\downarrow$ & Acc$\uparrow$ & R-TTFT$\downarrow$ \\
    \midrule
     -- & Receiver-only & 28.39 & 0.04 & 21.30 & 0.02 \\
    \midrule
    \multirow{3}{*}{Qwen3-0.6B}
     & Sharer-only & 21.87 & -- & 16.45 & -- \\
     & T2T & 33.08 & 0.59 & 24.94 & 0.56 \\
     & CacheWhisper & \textbf{37.74} & \textbf{0.08} & \textbf{32.72} & \textbf{0.14} \\
    \midrule
    \multirow{3}{*}{Llama3.2-1B}
     & Sharer-only & 33.51 & -- & 23.49 & -- \\
     & T2T & 33.26 & 0.25 & 25.89 & 0.23 \\
     & CacheWhisper & \textbf{37.77} & \textbf{0.09} & \textbf{31.40} & \textbf{0.14} \\
    \midrule
    \multirow{3}{*}{Gemma3-1B-it}
     & Sharer-only & 13.61 & -- & 12.19 & -- \\
     & T2T & 32.42 & 2.49 & 23.39 & 2.61 \\
     & CacheWhisper & \textbf{37.84} & \textbf{1.58} & \textbf{29.78} & \textbf{0.10} \\
    \bottomrule
    \end{tabular}}
    \caption{Cross-context results on HotpotQA and 2WikiMultihopQA with Qwen2.5-0.5B-Instruct fixed as the receiver. We report task accuracy (Acc, \%) and receiver-observed time-to-first-token (R-TTFT, s) per query.}
    \label{tab:cross_context}
  \end{table}

\subsection{Extension to Cross-context Collaboration}
In realistic multi-agent or distributed serving scenarios, different models may have access to complementary evidence rather than the same input context. Since CacheWhisper transmits thought sketches of the sharer's context and does not require the sharer and receiver to process the same context, we further examine whether CacheWhisper can support collaboration when the sharer and the receiver observe different contexts.

We construct cross-context experiments on HotpotQA and 2WikiMultihopQA. For each example, the ten retrieved paragraphs are split into two disjoint groups of five: one group is given to the sharer and the other to the receiver, with each side containing one supporting paragraph and four distractors. Thus, the receiver only observes partial evidence, and successful answering often requires incorporating information from the sharer's context. For each dataset, CacheWhisper is trained on the corresponding training split under the same cross-context partitioning scheme and evaluated on the validation split. The results in Table~\ref{tab:cross_context} show that CacheWhisper consistently improves over both Sharer-only and T2T across all sharer models. On HotpotQA, CacheWhisper reaches 37.74\%--37.84\% Acc, outperforming T2T and clearly exceeding the Receiver-only baseline of 28.39\%. On 2WikiMultihopQA, CacheWhisper obtains 29.78\%--32.72\% Acc, compared with only 23.39\%--25.89\% for T2T and 21.30\% for Receiver-only. This indicates that cache-derived thought-sketch transfer can effectively
communicate complementary evidence even when the two models do not share the same input context. In terms of latency, CacheWhisper also keeps R-TTFT much lower than T2T in most cases, especially for Qwen3-0.6B and Gemma3-1B-it sharers. These results suggest that CacheWhisper can serve as an efficient cross-context collaboration mechanism, where the sharer's latent representation helps the receiver incorporate complementary evidence with substantially lower overhead than text-based communication.


\end{document}